\documentclass[pdflatex,sn-mathphys-num,iicol]{sn-jnl}
\usepackage[T1]{fontenc}
\usepackage{amsmath,amssymb}
\makeatletter
\renewcommand{\bibfont}{\reset@font\fontfamily{\rmdefault}\small\selectfont}
\makeatother
\usepackage{hyperref}

\usepackage{graphicx}
\usepackage{booktabs}
\usepackage{tikz}
\usetikzlibrary{arrows.meta,calc}
\usepackage{fontawesome5}
\newcommand{\runin}[1]{\noindent\textit{\textbf{#1.}}}

\begin{document}

\title{The Post-Learning Era Has Arrived: Design of Nonlinear Imaging Operators by Mathematical Reasoning at Scale}
\author*[1]{\fnm{Diego} \sur{Marcondes}}\email{diego.marcondes@anu.edu.au}
\author[2]{\fnm{Ulisses} \sur{Braga-Neto}}
\affil*[1]{\orgdiv{Mathematical Sciences Institute and France-Australia Mathematical Sciences and Interactions ANU-CNRS International Research Lab}, \orgname{The Australian National University}, \orgaddress{\country{Australia}}}
\affil[2]{\orgdiv{Department of Electrical and Computer Engineering}, \orgname{Texas A\&M University}, \orgaddress{\country{USA}}}

\abstract{We are entering a post-learning era where algorithms will again be reasoned mathematically rather than simply learned from data. This revolution is made possible by the mathematical reasoning powers of AI at scale. Computer vision is the best known example of an area where interpretable operators derived from mathematical models have been replaced by black-box operators learned from data. In this paper, we show that a virtual lab of AI agents, which we call the AI-Morphologist, can successfully design nonlinear imaging operators by mathematical reasoning without trained models. A director agent derives an operator from a model of the images and of the phenomena they depict. Independent agents review its mathematics and empirical evidence, propose bolder ideas and bring domain knowledge, in rounds overseen by a human. A writer agent then explains, proves and corrects the final operator, and predicts where it is expected to fail. We apply the framework to two detection problems: suspicious calcification clusters in mammograms, and landmines in drone images. In both, the lab designed a transparent operator, in about 12 hours of reasoning with a frontier model, that was competitive with state-of-the-art neural networks trained on the same data. The mammography operator missed no woman with a suspicious region in the test set, and the landmine operator reached an average precision close to that of the best network, beating it in the frames taken from higher up, where the mines appear smaller. Every file produced by the labs is released, so each run can be audited and future labs can build on it, accelerating research in mathematical imaging.}
\maketitle

A revolution is under way in science and engineering where reasoning AI models can now autonomously solve hard problems outside the dominant paradigm of black-box learning from data. This became evident very recently, when two Millennium Prize Problems were solved by AI. In the first case, 10,000 coordinated AI agents produced an analytical proof and Lean formalisation that a smooth 3D fluid under a smooth external force can develop a finite-time singularity while keeping energy finite \cite{openai2026navierstokes}. In the second, a Lean-certified proof of the Riemann hypothesis was produced by the mathematician Levent Alpöge with heavy assistance from AI. 

Computer vision has been the best known example of an area where models derived from mathematical analysis were largely replaced by black-box models trained with enormous amounts of data \cite{o2019deep}. In this paper, we show that the coordinated mathematical reasoning powers of AI agents can autonomously solve non-trivial problems in computer vision without trained models. This could potentially bring about a paradigm shift in computing where logged, interpretable solutions to hard problems can be achieved by mathematical reasoning rather than black-box learning. 

More specifically, we propose the AI-Morphologist, a lab of agents that builds an imaging operator from a few examples, through a model of the images and of the phenomena they depict. Independent agents review it, in rounds, until a human stops the lab, and another agent then explains, proves and corrects the final operator. We apply the framework to two detection problems: suspicious calcification clusters in mammograms, and landmines in drone images. We aim to show that such a lab can produce operators that are transparent, mathematically grounded and competitive with neural networks trained on the same data, and that its whole design process can be recorded and audited. Released in full, the record of each lab run lets other researchers, and their own AI labs, study what earlier labs tried and where they failed, and build on it, accelerating research in mathematical imaging.

\section{Related work}

Closed-loop autonomous discovery systems, in which AI agents generate hypotheses, run experiments and revise their hypotheses from the results, are already an active field of research~\cite{guo2026toward}, and have recently automated the full cycle of AI research, from research idea to reviewed manuscript~\cite{lu2026towards}. The paradigm in the AI-Morphologist is similar in that the agents interact without intervention from humans or external agents, forming hypotheses and testing them on the data. However, humans set the goal of the image analysis problem and the operator is reasoned from a model of the images rather than learned from data. In addition, humans decide when the loop stops, so the process is not fully autonomous. 

Large language models have discovered programs by evolutionary search against an evaluator~\cite{romera2024mathematical} and built interpretable models, using the language model only while fitting them~\cite{singh2023augmenting}, and coding agents guided by empirical performance have recently written medical image segmenters that reach 99\% of the Dice score of nnU-Net when allowed to train networks, but 82\% with classical methods only~\cite{cao2026medical}. The AI-Morphologist differs from these in that empirical performance is not the only goal: the operator is derived from a model of the images, and its mathematical theory and explanation are judged as important as its performance. To our knowledge, the AI-Morphologist is the first instance of AI agents designing training-free image operators by mathematical reasoning.

In a very recent preprint \cite{balestriero2026platonic}, Randall Balestriero and Yann LeCun proposed Platonic Reasoning, a framework that uses formal theoretical guarantees rather than large-scale paired training data to enable language-based reasoning about arbitrary scientific modalities. This shifts the central problem from one of empirical data collection to one of provably optimal representation alignment, where the theory dictates what is structurally possible, and the architecture is designed to reach that theoretical ceiling. Rather than learning a new multimodal model from scratch, the method derives alignment through a small, mathematically motivated linear map between the anchor and the Platonic JEPA, whose geometry is governed by the theory's assumptions. Even though no model is trained on paired cross-modal examples, the approach is still not interpretable, whereas the AI-Morphologist is entirely transparent, all steps being logged and accessible to scrutiny.

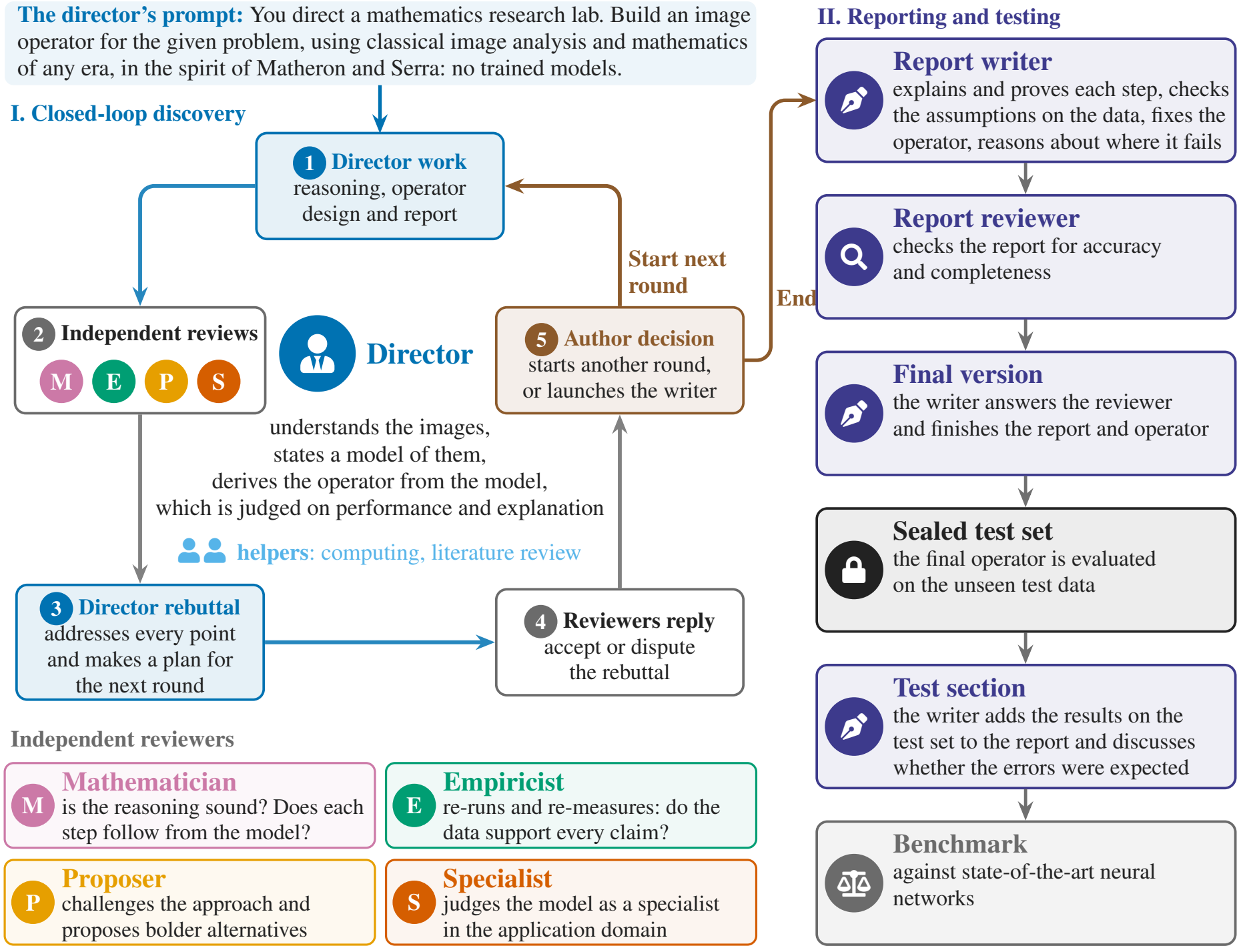
\begin{figure*}[!t]
\centering
\makebox[\textwidth][c]{\fontfamily{ptm}\selectfont
\definecolor{fwink}{HTML}{222222}%
\definecolor{fwdir}{HTML}{0072B2}%
\definecolor{fwhelp}{HTML}{56B4E9}%
\definecolor{fwM}{HTML}{CC79A7}%
\definecolor{fwE}{HTML}{009E73}%
\definecolor{fwP}{HTML}{E69F00}%
\definecolor{fwS}{HTML}{D55E00}%
\definecolor{fwgrey}{HTML}{6B6B6B}%
\definecolor{fwauth}{HTML}{8C5A2B}%
\definecolor{fwwri}{HTML}{3D3A8C}%
\begin{tikzpicture}[x=1cm,y=1cm,
  every node/.style={text=fwink},
  >={Stealth[length=1.9mm,width=1.5mm]},
  txt/.style={font=\fontsize{6.5}{7.6}\selectfont,inner sep=0pt},
  ttl/.style={font=\fontsize{7.6}{8.6}\selectfont\bfseries,inner sep=0pt},
  sub/.style={font=\fontsize{6.2}{7.2}\selectfont\itshape,inner sep=0pt},
  stp/.style={rounded corners=3pt,minimum width=24.5mm,minimum height=10.5mm,inner sep=2pt,align=center,
              font=\fontsize{6.3}{7.3}\selectfont,line width=0.7pt},
  badge/.style={circle,minimum size=4.3mm,inner sep=0pt,text=white,font=\fontsize{6.6}{6.6}\selectfont\bfseries,fill=#1},
  num/.style={circle,fill=#1,text=white,inner sep=0pt,minimum size=3.3mm,font=\fontsize{6}{6}\selectfont\bfseries},
  num/.default=fwink,
  flow/.style={->,line width=1pt,#1},
  ]
\useasboundingbox (0,0) rectangle (12.2,9.35);
\coordinate (C) at (3.72,5.02);
\def\R{2.50}

\fill[fwdir!7,rounded corners=2.5pt] (0,8.52) rectangle (7.45,9.35);
\node[anchor=west,txt,align=left] at (0.12,8.935)
  {\textbf{\color{fwdir}The director's prompt:} You direct a mathematics research lab. Build an image \\ operator for the given problem, using classical image analysis and mathematics \\ of any era, in the spirit of Matheron and Serra: no trained models.};
\draw[flow=fwdir] (3.72,8.52) -- (3.72,8.04);

\node[anchor=west,txt] at (0.05,8.22) {\textbf{\color{fwdir}I.\ Closed-loop discovery}};

\node[circle,fill=fwdir,text=white,minimum size=7.6mm,inner sep=0pt] at ($(C)+(-0.62,0.84)$) {\fontsize{11}{11}\selectfont\faIcon{user-tie}};
\node[anchor=west,ttl,text=fwdir,font=\fontsize{8.4}{9}\selectfont\bfseries] at ($(C)+(-0.14,0.84)$) {Director};
\node[anchor=north,txt,align=center] at ($(C)+(0,0.20)$)
  {understands the images,\\states a model of them,\\derives the operator from the model,\\which is judged on performance and explanation};
\node[anchor=north,txt,align=center,text=fwhelp] at ($(C)+(0,-0.98)$)
  {{\fontsize{7}{7}\selectfont\faIcon{user}\,\faIcon{user}}\enspace\textbf{helpers}: computing, literature review};

\node[stp,draw=fwdir,fill=fwdir!10] (s1) at ($(C)+(90:\R)$)
  {\tikz[baseline=-0.6ex]\node[num=fwdir]{1};\ \textbf{\color{fwdir}Director work}\\reasoning, operator\\design and report};
\node[stp,draw=fwgrey,fill=white] (s2) at ($(C)+(162:\R)$)
  {\tikz[baseline=-0.6ex]\node[num=fwgrey]{2};\ \textbf{Independent reviews}\\[1.5pt]
   \tikz[baseline=-0.6ex]{\foreach \L/\c [count=\i] in {M/fwM,E/fwE,P/fwP,S/fwS}\node[badge=\c] at (0.52*\i,0) {\L};}};
\node[stp,draw=fwdir,fill=fwdir!10] (s3) at ({$(C)+(162:\R)$} |- {$(C)+(234:\R)$})
  {\tikz[baseline=-0.6ex]\node[num=fwdir]{3};\ \textbf{\color{fwdir}Director rebuttal}\\addresses every point\\and makes a plan for\\the next round};
\node[stp,draw=fwgrey,fill=white] (s4) at ({$(C)+(18:\R)$} |- {$(C)+(306:\R)$})
  {\tikz[baseline=-0.6ex]\node[num=fwgrey]{4};\ \textbf{Reviewers reply}\\accept or dispute\\ the rebuttal};
\node[stp,draw=fwauth,fill=fwauth!10] (s5) at ($(C)+(18:\R)$)
  {\tikz[baseline=-0.6ex]\node[num=fwauth]{5};\ \textbf{\color{fwauth}Author decision}\\starts another round,\\or launches the writer};

\draw[flow=fwdir!85,line width=1.1pt,rounded corners=4pt]  (s1.west) -| (s2.north);
\draw[flow=fwgrey!85,line width=1.1pt] (s2.south) -- (s3.north);
\draw[flow=fwdir!85,line width=1.1pt]  (s3.east) -- (s4.west);
\draw[flow=fwgrey!85,line width=1.1pt] (s4.north) -- (s5.south);
\draw[flow=fwauth,line width=1.1pt,rounded corners=4pt]    (s5.north) |- (s1.east);
\node[anchor=west,txt,text=fwauth,align=left] at ([xshift=0.08cm,yshift=0.34cm]s5.north) {\textbf{Start next}\\\textbf{round}};

\node[anchor=west,txt] at (0.05,2.02) {\textbf{\color{fwgrey}Independent reviewers}};
\foreach \L/\c/\x/\y/\h/\t in {
   M/fwM/0.00/1.38/Mathematician/{is the reasoning sound? Does each\\step follow from the model?},
   E/fwE/3.78/1.38/Empiricist/{re-runs and re-measures: do the\\data support every claim?},
   P/fwP/0.00/0.42/Proposer/{challenges the approach and\\proposes bolder alternatives},
   S/fwS/3.78/0.42/Specialist/{judges the model as a specialist\\in the application domain}}{
   \draw[rounded corners=2.5pt,line width=0.6pt,draw=\c,fill=\c!6] (\x,\y-0.42) rectangle (\x+3.67,\y+0.42);
   \node[badge=\c] at (\x+0.28,\y) {\L};
   \node[anchor=base west,ttl,text=\c] at (\x+0.56,\y+0.15) {\h};
   \node[anchor=north west,txt,align=left,font=\fontsize{6.2}{7.2}\selectfont] at (\x+0.56,\y+0.07) {\t};}

\draw[flow=fwauth,rounded corners=4pt] (s5.east) -- ++(0.26,0) |- (8.05,8.37);
\node[anchor=west,txt,text=fwauth] at ([xshift=0.31cm,yshift=0.62cm]s5.east) {\textbf{End}};
\node[anchor=west,txt] at (8.05,9.18) {\textbf{\color{fwwri}II.\ Reporting and testing}};
\foreach \i/\c/\f/\h/\m/\t in {
  1/fwwri/pen-nib/Report writer/{}/{explains and proves each step, checks\\the assumptions on the data, fixes the\\operator, reasons about where it fails},
  2/fwwri/search/Report reviewer/{}/{checks the report for accuracy\\and completeness},
  3/fwwri/pen-nib/{Final version}/{}/{the writer answers the reviewer\\ and finishes the report and operator},
  4/fwink/lock/{Sealed test set}/{}/{the final operator is evaluated\\ on the unseen test data},
  5/fwwri/pen-nib/{Test section}/{}/{the writer adds the results on the\\test set to the report and discusses\\whether the errors were expected},
  6/fwgrey/balance-scale/{Benchmark}/{}/{against state-of-the-art neural\\networks}}{
  \pgfmathsetmacro{\y}{9.922-1.552*\i}  
  \draw[rounded corners=3pt,line width=0.7pt,draw=\c,fill=\c!8] (8.05,\y-0.61) rectangle (12.2,\y+0.61);
  \node[circle,fill=\c,text=white,minimum size=5.8mm,inner sep=0pt] at (8.42,\y) {\fontsize{7.5}{7.5}\selectfont\faIcon{\f}};
  \node[anchor=base west,ttl,text=\c] (h) at (8.80,\y+0.30) {\h};
  \node[anchor=base west,sub,text=\c] at ([xshift=4pt]h.base east) {\m};
  \node[anchor=north west,txt,align=left,font=\fontsize{6.3}{7.4}\selectfont] at (8.80,\y+0.20) {\t};
  \ifnum\i<6 \draw[flow=fwink!65,line width=0.9pt] (10.12,\y-0.62) -- (10.12,\y-0.932);\fi}
\end{tikzpicture}%
}
\caption{The AI-Morphologist.}
\label{fig:framework}
\end{figure*}

\section{The AI-Morphologist}
\label{S1}

In this section, we describe a closed-loop discovery framework in which AI agents develop image operators by mathematical reasoning. One agent designs the operator and independent agents review it, in rounds, until a human, \textit{the author}, decides to stop. Then an independent agent explains, proves and corrects the final operator before it is evaluated on a sealed test set, as described in Figure~\ref{fig:framework}. Below, we detail this loop, how the prompts of the agents were calibrated, and the AI models and hardware used in the examples.

\runin{Closed-loop discovery for operator design} The main AI agent, which we call the \textit{lab director}, is prompted to design an image operator for a given problem, using classical image analysis and mathematical methods, in the mathematical morphology tradition pioneered by G.\ Matheron and J.\ Serra, with no \textit{trained} models. The goal is to show that a transparent operator can compete with black-box methods. The director is given access to some input and target images, and told that the designed operator will be judged on two aspects, and that it needs both: its performance on an unseen test set and its \textit{explanation}, as judged by four independent reviewers, described below. It should deploy agents, which we call \textit{helpers}, to perform computing tasks, while it checks their results and is responsible for the reasoning, the model, the derivations, and the decisions.

The lab must develop the operator from a theoretical model of the images and the phenomena they depict, with each step derived from the model and each parameter estimated from the data. It should not select a step in a data-driven or heuristic way, and all steps must follow from the theoretical model and be accompanied by their mathematical reasoning and proofs. The problem description prompt explains the available data, how it was collected and the practical problem at hand. The director prompt asks the director to deploy an agent to review the literature on the practical problem, and the problem description says what to search for, e.g., in Example~1, the radiology of breast calcifications, their pathology, and the physics of how a mammogram forms. The search should not focus on methods or models, but nothing prevents the agent from doing so. Finally, the director is given some ground rules: use no trained models, never seek the test set, and state where each number and idea came from. The director prompt is in Appendix~\ref{ap1}, and all other prompts are in the paper repository at \url{https://github.com/dmarcondes/ai_morphologist}.

When the director is satisfied with the operator, it writes a report detailing what was done in the round, in particular the mathematical reasoning, the tests, and the findings. It also explains the current steps of the operator with their justification. The lab's work, including the report, code, notes and logs, is then reviewed by four independent reviewers: a mathematician (M), one that checks the computations, empirical evidence and compliance with the rules (E), one that proposes bold ways of improving the operator (P), and a specialist in the domain of application that evaluates whether the operator makes sense from a practical perspective (S). 

Reviewers M and E check the mathematical reasoning and the empirical tests, respectively, and write a report containing their findings and proposals on how they would address the raised issues. Reviewer P should reason from the images and the practical problem, trying to understand why the lab operator makes mistakes. Its review should identify information in the images that the lab's model does not consider, or considers wrongly, to steer the lab to explore different approaches. Finally, reviewer S should judge the lab's model of the image as a domain specialist would, and discuss how the knowledge of its field could improve the operator. The reviewers work independently and cannot see each other's reviews at this point.

The reviews are submitted to the director, which writes a rebuttal addressing every point raised, either by stating how it will address it in the following round or by explaining, with evidence, why it will not. The same reviewers receive the other reviewers' reports and the director's rebuttal, and reply to it, accepting or disputing each answer. This response is the end of the round. With the assistance of AI, the content of the round, in particular the mathematical soundness and the opportunity to improve the performance and explanation of the operator based on the reviewers' comments, is evaluated by an author who decides, without interfering with the lab's work or evaluating the operator on the test data, whether to continue to the next round.

In the following round, the director continues working on the original instructions, with the reviewers' feedback, and the round ends only after the director is satisfied, and all points have been addressed as outlined in the rebuttal. Its report and operator then go to fresh, independent reviewers, who have access to all the lab material, reviews, rebuttals, and responses from previous rounds. The rounds are orchestrated by an agent who monitors the lab's work and communicates with the author, launching, when authorised, the next round. No external agent or human interferes with the lab's work. All the reports and files generated by the runs of the examples in this paper can be found in the repository.

When the author decides to end the lab, the current operator is handed to an independent agent, the \textit{writer}, tasked with writing a detailed report explaining the mathematical reasoning behind the operator, stating and proving results that support theoretical choices, and providing empirical evidence that the assumptions are satisfied in the available data. It should fix any issues that it finds, explain each step of the operator and reason about the cases in which it is expected to make mistakes. This report is then reviewed by another independent agent for accuracy and completeness, and sent back to the writer for it to prepare a final version. The final operator is then evaluated on the test set, whose results are never seen by the lab and are seen by the writer only after its final version is frozen, and a section is added to the report explaining the mistakes made on the unseen data and whether they were expected. Finally, the operator is benchmarked against state-of-the-art neural networks. The complete closed loop is shown in Figure~\ref{fig:framework}.

\runin{The AI-Morphologist is transparent and auditable} 
A run of the lab produces hundreds of thousands of lines of code, reports, reviews, notes, logs, transcripts and data tables: about 290,000 in Example~1 and 400,000 in Example~2. Too large to read in full, this record can be explored with AI to understand how the lab worked and to audit the run, as we did in this paper. To support open science, these files should be made public, as we do for both examples. Other researchers can then explore them with AI, and their own AI labs could start by studying what earlier labs found and where they failed, building on that work instead of repeating their mistakes, accelerating research in the area. We emphasise that, although the AI models that run the lab are black boxes, what they produce is not. Every step of the lab's work is recorded in the repository and can be audited. More importantly, the operator it designs is transparent: each step has a meaning in terms of the images and the problem, is derived from an explicit model, and comes with a statement of what it computes and where it is expected to fail.

\runin{Agent calibration} Since the behaviour (but not the output) of AI agents is a black box, the closed-loop structure described above had to be calibrated by empirical testing. With the assistance of AI, we considered many scenarios, in particular whether the prompt should constrain \textit{how} the lab works. We observed qualitatively that having a detailed prompt leads to a \textit{bureaucratic} director, which focuses on following the rules instead of solving the problem ambitiously. For example, if instructed to pre-register each hypothesis that will be tested or rigorously prove every mathematical claim, each proof checked by another agent, the director starts focusing on these tasks and makes little progress on the operator. We therefore decided to consider a simpler prompt, which only outlines the objective, how the operator will be evaluated and some ground rules, leaving the director to decide how to achieve them.

The most important part of the loop, the one that leads to self-improvement, is the review. We first considered only reviewers M and E, which led to the design of operators that were mathematically sound and correctly based on the empirical evidence, but not sophisticated enough. Since these reviewers point out mistakes, their reviews led the lab to work mainly on fixing minor issues instead of improving the operator after the first round. We therefore introduced reviewer P to push the lab to be more ambitious and explore new, principled ideas at each round. This led to an improvement, but the lab was still disregarding important information about the practical problem, for example, what exactly breast calcifications are and what, in radiology, distinguishes benign from malignant ones. To address this, we added the specialist S to point out to the lab how the operator could be improved by considering what is known about the phenomena being represented in the images. These four reviewers are meant to ensure that the work of the lab is based on theory (M) and evidence (E), that it has ambition and tries new ideas to improve the operator at each round (P), and that it leverages practical knowledge (S). AI assisted in writing the final prompts.

\runin{AI models and hardware} The lab was run on Claude Code (Anthropic) in a sandbox in which the agents had restricted access to files and to the internet, which could only be accessed through a proxy connection that restricted access to the test set. There was no evidence that the agents accessed the test set in the examples. The director, the reviewers M, P and S, and the writer and its reviewer were run with high effort on the \textit{Fable 5.2} model, which was the cutting-edge Claude model for mathematical reasoning at the time the examples were run, while reviewer E, whose work is mostly re-running and re-measuring, and the helpers, which perform more mechanical tasks that do not require complex reasoning, were run on the \textit{Opus 5.5} model. The agents were instructed to use the helpers in parallel for mechanical tasks. The reviewers could also deploy helpers. The examples were run with a Claude subscription. As a reference, we report the estimated cost of each run at Anthropic's list API prices of December 2026.

The examples were coded, deployed, monitored and audited with the assistance of Claude Code, which also helped to summarise the lab's work and check the claims of this paper against the files of the runs. The AI-Morphologist ran on a laptop with Ubuntu 26.04.1 LTS, Intel Core i7-1355U, and 16 GB RAM. The code for replication and all files generated by the lab during the examples are available at \url{https://github.com/dmarcondes/ai_morphologist}.

\section{Example 1: Mammographic calcification detection}
\label{S2}

\begin{figure*}[!t]
\centering
\makebox[\textwidth][c]{\fontfamily{ptm}\selectfont\scalebox{0.9}{\input{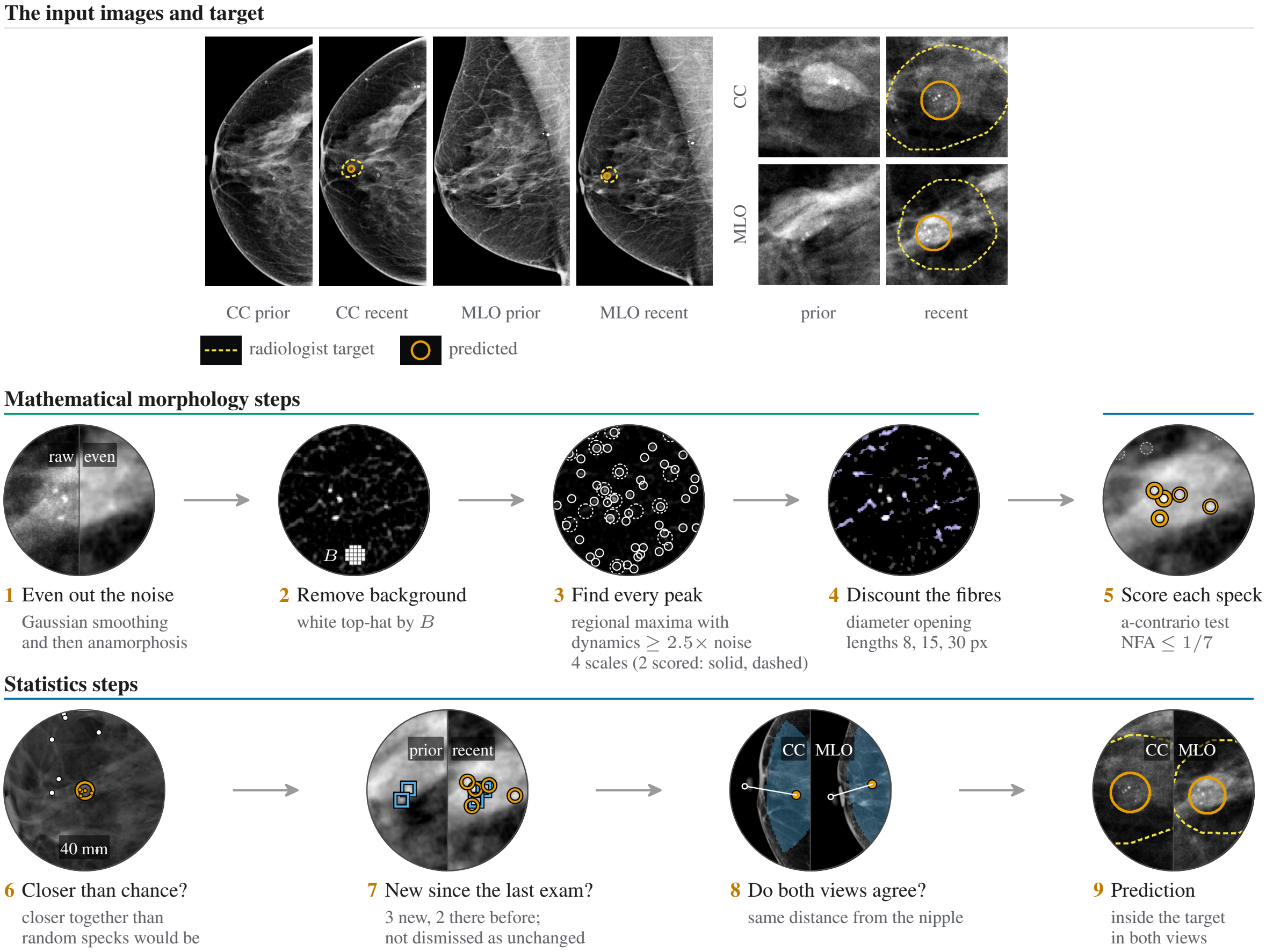}}}
\caption{Overview of the final operator of Example~1 applied to one woman of the training set. The detailed explanation of the operator can be found in the repository.}
\label{fig:operator}
\end{figure*}

In the first example, the lab was tasked with detecting suspicious clusters of micro-calcifications in screening mammograms. Calcifications are deposits of calcium in the breast that appear as small bright objects in a mammogram. Most of them are benign, but clusters of small irregular calcifications, in particular when they follow a duct or are new since the previous exam, are among the earliest signs of breast cancer. Detecting them is a classical problem of image analysis \cite{cheng2003computer}, in which mathematical morphology has a long history \cite{betal1997segmentation,dengler1993segmentation,wirth2004contrast,zhao1992morphology}. This is a hard problem because the calcifications can be very small, are seen through a textured background of glandular tissue, fibres and vessels, and the suspicious ones differ from the benign ones by their form, distribution, and evolution in time rather than by their brightness.

\runin{Data and problem} We considered the Cyprus breast micro-calcifications dataset \cite{loizidou2025dataset,loizidou2021}, with the mammograms of 100 women. Each woman has four images of one breast: the craniocaudal (CC) and mediolateral oblique (MLO) views of a recent screening and of the previous one, about two years earlier. Half of the women had at least one suspicious micro-calcification finding (BI-RADS 4--5) in the recent exam, and the other half were classified as normal or benign. Two radiologists, in consensus, marked the calcifications and circled every suspicious region, and these regions are the targets. We split the women at random into a training set of 38 women, 19 with a suspicious region and 19 without, given to the lab, and a sealed test set of 60 women, 30 with a suspicious region, with 64 target regions in total (two women with identical images but opposite labels were excluded). 

The problem description prompt explains the data, how a mammogram forms and what is known about calcifications. The operator receives the four images of a woman and should return, for each image, the calcifications it finds and the suspicious regions, each with a score and a threshold. A woman is suspicious if the score of at least one region on her recent images reaches the threshold. The operator's performance is measured on the regions and on the women by four kinds of errors: target regions not found, falsely flagged regions, women with a suspicious region not flagged, and women without one who are flagged. A target region is found if the centroid of a flagged region lies inside it or within 2\,mm of it. The prompt says that the most important error is a woman with a suspicious region not flagged. The complete problem prompt can be found in the repository.

\runin{The lab run} In the first round, while a helper reviewed the literature, the director studied the images. Its report presents a model of what is in them and of what the goal is, derives each step of the operator from it, and measures each step on the training women. However, its path was not linear. It tried and abandoned several operators and kept a record of the alternatives it built, measured and did not adopt. As the prompt required, it did not set constants by minimising the error counts, but several structural choices were adopted after measuring them on the training women. Its report states and proves the properties of each step, and is candid about their weaknesses, e.g., that the operator detects clusters of calcium but does not know what makes them suspicious.

The reviewers were the engine of the lab. They reproduced the director's results and checked its numbers and proofs. From different perspectives, three of the four reviewers converged on the same diagnosis: the operator did not know what a calcification is, as an object with a form, and compared the previous and recent exams too loosely. The director accepted this diagnosis, contested some points with evidence, and committed to a plan that it built in the second round. The reviewers also made mistakes, which they corrected themselves or which the director and the other reviewers corrected in the response step.

In the second round, the director rebuilt the operator around this diagnosis. Mathematically, the model improved where the reviewers had pointed: it now describes the calcification as an object, with a body, and compares the two exams through registered objects, with more propositions about what each step computes. The lab was stopped after two rounds because, based on the reviews of round two, there was no clear evidence that there would be significant improvements in round three.

The writer's work was mainly mathematical. It checked every statement of the model and every proposition against what the code computes, found the ones that were false or unproved, replaced the false ones with proved statements and marked the unproved ones as such, correcting the code where the proof required it and keeping the correction, even when the training errors became slightly worse. It also classified every constant as estimated, derived or set by judgement, and derived from the model, before the test, the conditions under which the operator makes mistakes, which accounted for 10 of the 14 target regions not found on the test set, but not for most false regions. The final report, which has 59 pages detailing the mathematical theory, the choices and the final operator, is available in the repository, together with an AI-written condensed version.

The final operator has two parts, illustrated in Figure~\ref{fig:operator}. The first part is morphological and isolates the candidate calcifications. The image is smoothed and transformed by an anamorphosis \cite{karssemeijer1993adaptive} so that a contrast is measured in units of the noise at each grey level. A white top-hat by a small disc \cite{serra1983image} then removes the background and keeps the small bright details, and the regional maxima that stand out by enough of their dynamics \cite{grimaud1992new} are kept as candidate specks, at four scales. Since fibres, vessels and ducts also produce bright maxima, a diameter opening measures how far each speck rises above the long structures it lies on, discounting what is long, and the specks that lie in one calcified body, the level set with the sharpest edge, form one object.

The second part is statistical, and most of its decisions are a-contrario tests \cite{desolneux2008gestalt}, which keep a structure only if its number of false alarms under a model of chance is small. Each object is first scored against the specks of the tissue, and those that stand out are kept as calcifications. Then the operator tests whether a cluster of candidates is closer together than random specks would be, whether the cluster is new or has grown since the prior exam, and whether a cluster in one view is matched by a cluster in the other view at the same distance from the nipple. A region is flagged when the evidence of these tests, in one view or in both, is strong enough, or when a single large calcification is new since the prior exam, and a woman is flagged when at least one region is flagged on her recent images. The works cited above are those the director named as the main source of each idea. The full details, with the proof of what each step computes, can be found in the writer's report in the repository.  

Diameter openings are attribute openings \cite{breen1996attribute}. A-contrario detection has been applied in breast imaging to spots in simulated mammographic textures \cite{grosjean2009} and to spicule convergences \cite{palma2014,desolneux2016}, false-positive control of multiscale top-hats under a noise model goes back to \cite{rick1999}, and significance tests of calcification clustering to the scan statistic of \cite{priebe1997}, while temporal and two-view analyses of calcification clusters have relied on trained classifiers \cite{filev2008,sahiner2006}. An AI-assisted literature review found no instance of their combination in a single training-free pipeline, so to our knowledge the operator developed by the lab is novel, although based on known ideas.

\begin{table*}[!t]
\centering
\caption{Errors on the sealed test of Example 1. AUC: area under the ROC curve of the women's scores (highest region score of each woman). Reasoning: cumulative hours during which at least one agent was generating a reply (tool runs and waits excluded). Running: cumulative wall-clock hours of the lab's work. Price: estimated list API price up to that round. nnU-Net: training time on one H200 GPU.}
\label{tab:test}
\setlength{\tabcolsep}{3pt}
\footnotesize
\begin{tabular}{lcccccccc}
\toprule
 & \multicolumn{2}{c}{Target regions} & \multicolumn{3}{c}{Women} & \multicolumn{2}{c}{Time (h)} & Price\\
\cmidrule(lr){2-3}\cmidrule(lr){4-6}\cmidrule(lr){7-8}
Method & not found (\%) & false (\%) & missed (\%) & false (\%) & AUC & reasoning & running & (US\$)\\
\midrule
Lab, round 1 & 33 & 56 & 7 & 23 & 0.920 & 2.0 & 6.3 & 64\\
Lab, round 2 & 22 & \textbf{47} & \textbf{0} & 33 & 0.932 & 7.2 & 15.7 & 309\\
Writer (final) & 22 & 48 & \textbf{0} & 33 & 0.932 & 12.5 & 24.5 & 653\\
Author intervention (post-hoc) & \textbf{17} & 48 & \textbf{0} & 33 & \textbf{0.938} & -- & -- & --\\
\midrule
nnU-Net & 44 & 78 & 23 & \textbf{10} & 0.835 & -- & 12.2 & --\\
GMIC & -- & -- & 3 & 53 & 0.920 & -- & -- & --\\
HDoGReg & 28 & 81 & \textbf{0} & 50 & 0.728 & -- & -- & --\\
\bottomrule
\end{tabular}
\end{table*}

\runin{Results} The errors on the test set are in Table~\ref{tab:test}. The lab's final operator, at the end of round two, missed no woman with a suspicious region and found 78\% of the target regions, with a women's AUC of 0.932 based on the highest-scored region. The majority of its errors were false positives, as it flagged 10 of the 30 women without a suspicious region, and 47\% of the regions it flagged (44 of 94) were not a target. In general, the errors improved from the first to the second round and the errors of the writer's operator, with its minor corrections, did not differ much from those of the lab's final one.

We compared the operator with three neural networks, all given only the recent images. First, we trained an nnU-Net \cite{isensee2021}, a state-of-the-art self-configuring framework for medical image segmentation, in its residual-encoder configuration ResEnc L (2D) \cite{isensee2024}, on the recent images of the same 38 women. On the test set, it missed more women and regions than the designed operator, and 78\% of its regions were false, with a women's AUC of 0.835, but it flagged fewer women without a suspicious region, 3 of 30. We also considered GMIC \cite{shen2021}, a model with public weights trained on a large screening dataset, used as released, without fine-tuning on these data, which gives a score per woman, but does not score regions. Its AUC of 0.920 equalled that of the lab's first-round operator, and with the threshold set on the 38 training women, on the test set it missed one woman with a suspicious region and flagged 16 of the 30 without one. Finally, we applied HDoGReg \cite{marasinou2023}, a micro-calcification detector with public weights trained on INbreast \cite{moreira2012}, also used as released, whose calcifications we grouped into regions, with the threshold set on the training women with a suspicious region, by the same rule as for GMIC. It missed no woman, but flagged 15 of the 30 without a suspicious region, did not find 28\% of the target regions, and 81\% of its regions were false, with an AUC of 0.728. On this test, the transparent operator was therefore as accurate as the best of these networks.

The writer then examined the 27 test women on whom its operator made a mistake. In its reading of the images, which is not a radiologist's, of its 47 false regions (of 97 flagged), 10 were tissue, but 34 were calcifications that the radiologists did not circle, 12 of them along calcified vessels and 7 single coarse calcifications split into several objects, and 3 could not be classified. Five of the ten falsely flagged women were flagged by such calcifications and five by tissue. Its conclusion is that the model says what a calcification looks like, what a cluster of them is against the tissue and what is new, but not what makes calcium suspicious. This indicates that having a \textit{human in the loop}, a radiologist, could improve the results by developing a model of malignancy to apply to the regions flagged by the operator. Four of the 14 target regions not found were lost by the rules of cluster selection, for example the minimum distance of 15\,mm between clusters, which drops a second focus of the same lesion. The writer also showed that the absence of missed women is fragile, as one woman was flagged only by a tissue cluster far from her lesion, with a final score of 0.01. These are the mistakes that a further round of the lab, or a human in the loop, could address, and we note that they could be stated precisely, because every step of the operator has a meaning in terms of the image and the problem being solved, something that black-box methods lack. 

Indeed, as a post-hoc analysis, we changed the clustering step of the operator to address the failure mode identified, so that two nearby clusters are merged into one region only when an a-contrario merging test \cite{cao2007} finds their union more meaningful than the two clusters taken separately, replacing the fixed minimum distance of 15\,mm between clusters and the clearing of candidates within 10\,mm of a detected cluster, the rules set in the operator. We also changed the matching rule: a target region is found when any point of a flagged region, rather than its centroid, lies within 2\,mm of it. We see in Table~\ref{tab:test} that the new clustering rule recovered the second focus of a lesion in both views of one woman, so that only 11 of the 64 target regions were not found (17\%, against 22\% before), at the cost of one more false region (48 of 100 regions, against 47 of 97), while the errors on women were unchanged and the AUC rose from 0.932 to 0.938. This simple intervention underscores the possibility of improvement by having a human in the loop.

\section{Example 2: Landmine detection in drone images}
\label{S3}

\begin{figure*}[!t]
\centering
\makebox[\textwidth][c]{\fontfamily{ptm}\selectfont\scalebox{0.9}{\input{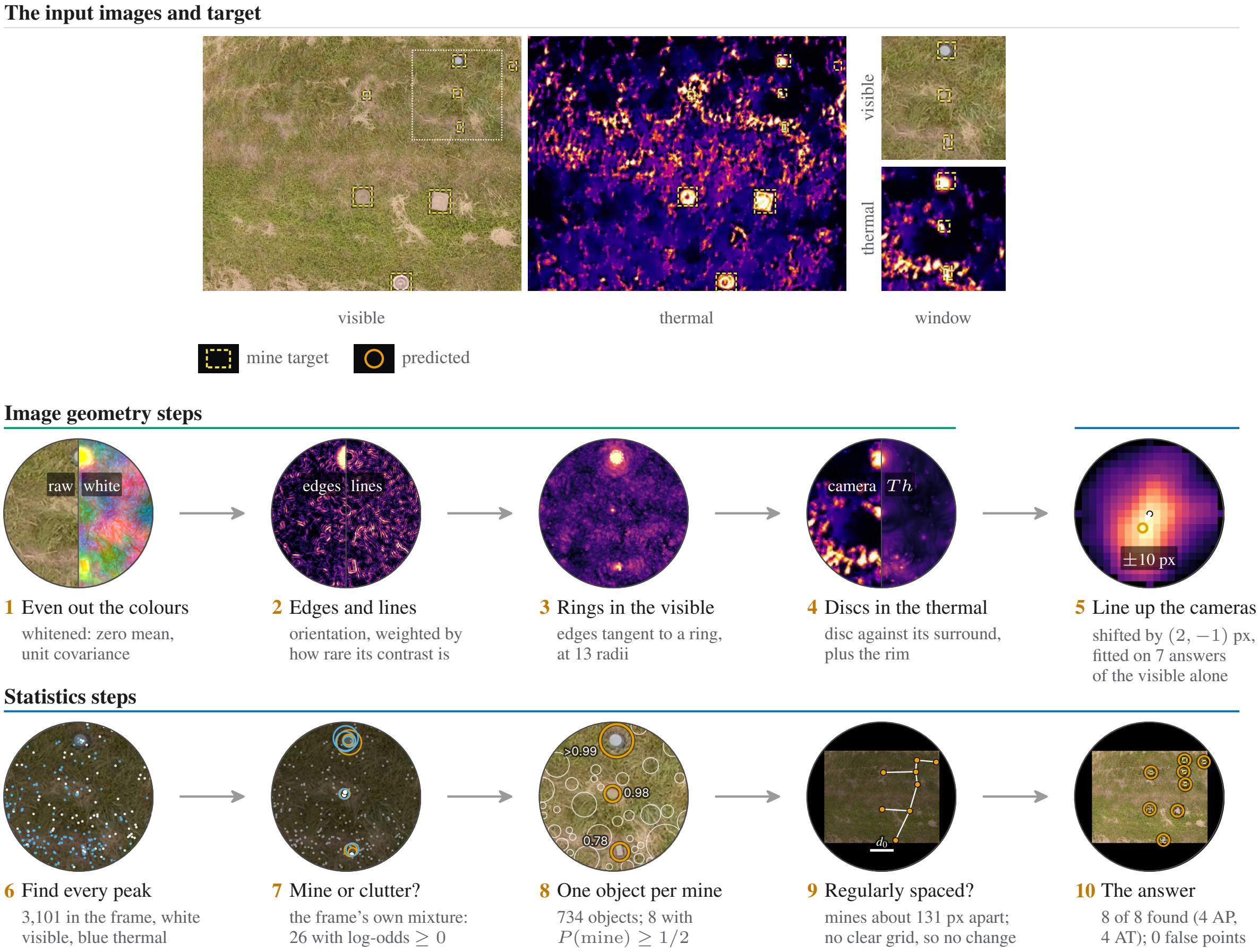}}}
\caption{Overview of the final operator of Example~2 applied to one frame of the sealed test set. The detailed explanation of the operator can be found in the repository.}
\label{fig:mines}
\end{figure*}

In the second example, the lab was tasked with detecting surface-laid landmines in drone frames from a visible and a thermal camera, a problem now increasingly addressed by trained detectors \cite{barnawi2022comprehensive}, although mathematical morphology has been applied to mine detection in multispectral aerial images in the past \cite{banerji1998morphological,braga1998detecting}. It is hard because anti-personnel mines span a few pixels among the many small compact objects of the ground, and the thermal contrast of a mine changes with the season and the time of day, and can vanish or reverse.

\runin{Data and problem} We considered the AMLID dataset \cite{gallagher2025amlid} containing frames of a field with anti-personnel (AP) and anti-tank (AT) mines, made of plastic or metal, from flights in the morning, at noon and in the afternoon, each with a visible image and a thermal image registered to it by the dataset's authors, and with the mines labelled by a box. The lab was given the 217 January frames (399 AP and 1,364 AT boxes), and the sealed test set was the 880 May frames (2,241 AP and 6,474 AT boxes), so the test also evaluates robustness to a change of season. The operator receives the two images of a frame and returns scored points and a threshold. A point flags a mine if it lies inside its box or within 2 pixels of it, and the errors are of three kinds: AP mines not flagged, AT mines not flagged and flagged points that do not match any mine, none named in the prompt as the most important.

\runin{The lab run} In the first round, the director modelled a mine as a small compact object with a regular rim, seen in the visible image as edges that follow a circle, and in the thermal image as a body warmer or colder than the ground around it. As the ground changes from frame to frame, with the season and the time of day, the operator measures how unusual each such object is compared with the rest of the same frame, so that a score means the same in every frame, and it flags the objects that are more likely than not to be mines.

As in Example~1, the reviewers reproduced the director's results, found errors in its statistics and showed that the thermal part could not see a cold metal mine. Their most useful contribution was reviewer P's reconstruction of the layout of the field from the training frames concluding that the mines were laid in a regular pattern and that many of the operator's false answers were actually mines that had not been boxed in that frame. In the second round, the director used this pattern, so that an object at the expected distance from the other mines is more likely to be a mine, and fixed its statistical model. In the third round, after a reviewer showed that the scores were right only because two errors cancelled, the director repaired these errors, relied on the pattern only as far as the mines of a frame appear to follow one, and corrected the residual misalignment of the thermal image (a median of 4 pixels). This round did not reduce the errors on the training frames, but made the score the probability of a mine. As the improvement from round two to three was marginal, and the reviews provided no evidence that a fourth round would help, the author stopped the lab after three rounds.

The writer's work was again mainly mathematical. In a 27-page report, it corrected two groups of constants and one step that did not compute what the lab said it did, namely how the probability of a mine accounts for the unknown number of mines in the frame. It withdrew another correction after its reviewer showed it was wrong. Before the test, it derived 15 situations in which the operator fails.

The final operator again has two parts, illustrated in Figure~\ref{fig:mines}. The first is geometric. The colours of each frame are whitened by their covariance, as in the RX detector \cite{reed1990}, and each pixel votes for the orientation of its edge or thin line, given by the structure tensor of the colour image \cite{dizenzo1986,forstner1987,bigun1987} and by the Hessian \cite{lindeberg1998,steger1998}, with a weight that says how rare its contrast is in the frame. A visible statistic measures how well these orientations follow circles of 13 radii, a Hough-type circle statistic, and a thermal one adds the contrast of a disc against its surround. The thermal image is first aligned with the visible one, by the shift under which the objects answered by the visible image alone have the largest thermal statistic. Unlike in Example~1, this part comes from the differential geometry of images, scale-space and orientation analysis, rather than from mathematical morphology.

The second part is again statistical and, as in Example~1, assesses each candidate against the background of its own image, in the spirit of a-contrario tests \cite{desolneux2008gestalt}, although the background is estimated from the frame rather than fixed in advance. The peaks of both statistics are scored by how unusual they are among the frame's own peaks, with a near-exponential law of extremes \cite{pickands1975,balkema1974}, whose scale is estimated from the frame's tail as in \cite{epstein1953} and whose shape is estimated on the training frames. A mixture of background and mines, fitted in each frame by EM \cite{dempster1977} with priors estimated on the training frames, then gives each object its probability of being a mine. The use of the regular spacing of the mines, suggested by reviewer P, and the correction of the thermal alignment, suggested by reviewer S, were formulated by the lab itself. The works cited above are those the director named as the main source of each idea.

Circle detection by voting goes back to the Hough transform \cite{duda1972}. Gradient voting over mine-sized radii and top-hats by a disc were applied to infrared images of mines \cite{messelink2002}, and thermal disc-versus-ring contrasts were fused with optical evidence on drone images \cite{popov2022}, both with trained classifiers, while the recent methods for drone visible and thermal images are trained networks \cite{gallagher2025multi,barnawi2022comprehensive}. A-contrario detection of spots against their surround has been studied in textured images \cite{grosjean2009}, extreme-value tails have set target-detection thresholds \cite{broadwater2010}, and the statistics of minefields, mixtures separating mines from clutter \cite{byers1998} and the regular spacing of mines as evidence \cite{lake1997,walsh2002,trang2009}, were developed for earlier airborne surveys. Again, an AI-assisted literature review found no instance of their combination in a single training-free pipeline, so to our knowledge the operator developed by the lab is once again novel, although based on methods in the literature.

\begin{table*}[!t]
\centering
\caption{Errors on the sealed test of Example 2. Average precision: area under the precision–recall curve of all scored points returned, whatever the threshold, pooled over the frames. Size: average precision of all mines in the frames grouped by the median size of their AT boxes, a proxy of the drone's height. All frames: AP and AT mines not found (\%), flagged points that matched no mine per frame, and average precision of all mines. RF-DETR and YOLO11m: trained on the visible images of the same 217 frames. Reasoning, running and price as in Table~\ref{tab:test}. Networks: training time on one H200 GPU. }
\label{tab:mines}
\setlength{\tabcolsep}{2.5pt}
\footnotesize
\begin{tabular}{lccccccccccccccr}
\toprule
 & \multicolumn{4}{c}{Missed by material (\%)} & \multicolumn{4}{c}{Avg.\ precision by size (px)} & \multicolumn{4}{c}{All frames} & \multicolumn{2}{c}{Time (h)} & Price\\
\cmidrule(lr){2-5}\cmidrule(lr){6-9}\cmidrule(lr){10-13}\cmidrule(lr){14-15}
Method & \multicolumn{2}{c}{AP} & \multicolumn{2}{c}{AT} & ${>}34$ & 20--34 & 15--20 & ${<}15$ & AP & AT & False & Avg. & & & \\
 & plastic & metal & plastic & metal & & & & & (\%) & (\%) & /frame & prec. & reas. & run. & (US\$)\\
\midrule
Lab, round 1 & 71 & 84 & 8.4 & 46.1 & 0.844 & 0.859 & 0.838 & 0.768 & 77 & 14.4 & 0.38 & 0.833 & 1.5 & 6.9 & 47\\
Lab, round 2 & 65 & 72 & 4.9 & 34.2 & 0.842 & 0.873 & 0.863 & 0.819 & 68 & 9.5 & 0.78 & 0.856 & 4.6 & 13.6 & 212\\
Lab, round 3 & \textbf{61} & 67 & 3.1 & 30.5 & 0.837 & 0.871 & \textbf{0.871} & \textbf{0.878} & \textbf{63} & 7.4 & 0.78 & 0.867 & 8.2 & 23.1 & 437\\
Writer (final) & \textbf{61} & \textbf{66} & \textbf{3.0} & 30.1 & 0.843 & 0.871 & \textbf{0.871} & 0.877 & \textbf{63} & \textbf{7.3} & 0.83 & 0.868 & 11.5 & 29.1 & 656\\
\midrule
RF-DETR & 69 & 82 & 5.4 & \textbf{22.4} & \textbf{0.912} & \textbf{0.883} & 0.869 & 0.848 & 75 & 8.0 & \textbf{0.25} & \textbf{0.877} & -- & 0.4 & --\\
YOLO11m & 82 & 79 & 13.6 & 44.0 & 0.806 & 0.779 & 0.673 & 0.617 & 81 & 18.4 & 0.61 & 0.722 & -- & 0.3 & --\\
\bottomrule
\end{tabular}
\end{table*}

\runin{Results} The errors on the test set are in Table~\ref{tab:mines}. The writer's operator did not find 63\% of the AP and 7.3\% of the AT mines, flagged 0.83 false points per frame, and its average precision was 0.868. Each round found more mines of every material, in particular metal mines (missed AP metal mines fell from 84\% to 67\%, AT metal from 46.1\% to 30.5\%), at the cost of more false points from the first round to the second. The gain was in the frames where the mines appear smallest: from the first round to the third, the average precision in these frames rose from 0.768 to 0.878, while in the frames where the mines appear largest it stayed about the same. The writer's corrections changed little.

We trained the best detector of the AMLID benchmark \cite{gallagher2025multi}, RF-DETR \cite{rfdetr}, in its medium size, and the best of its YOLO versions, YOLO11 \cite{yolo11}, in its medium size (YOLO11m), on the visible images of the same 217 frames, starting from the pretrained weights their authors released and with the default thresholds of their libraries. We also trained networks given the thermal image, alone or blended with the visible one, but they performed worse. The designed operator and the best network, RF-DETR, were on par, with different strengths. The operator missed fewer mines of three of the four kinds, in particular AP metal mines (66\% against 82\%), while the network missed fewer AT metal mines (22\% against 30\%), a weakness of the operator that the lab itself had reported for the frosty January mornings, and flagged about a third as many false points. Their average precisions were close (0.868 against 0.877), but they depended differently on the apparent size of the mines: the network was better in the frames where the mines appear largest (0.912 against 0.843), and degraded as they get smaller, while the operator, which searches every frame over all radii, kept its precision and was better in the frames where they appear smallest (0.877 against 0.848). YOLO11m missed more mines of every material and had a lower average precision at every size than the operator. The transparent operator, designed without learned weights, was therefore highly competitive with state-of-the-art networks trained on the same data.

Before the test, the writer had derived where the operator must fail and made ten predictions about the test set. Of those that could be checked, three were confirmed, notably that more AP than AT mines would be lost in every session, and three were contradicted, notably that the morning, not noon, would lose the largest share of AT mines. The writer traces the higher loss of AP mines in May, 63\% against 21\% in January, to two causes: the May annotations mark three times as many AP mines per morning frame than the January ones, presumably the least visible ones, and in May most small mines do not stand out by their rim against the ground. It concludes that the model lacks a way to see a small body that does not stand out by its rim, the error that a further round of the lab would have to address. The networks also miss most of these mines (RF-DETR 75\% of the AP mines), suggesting that this is partly a limit of the data.

\section{Discussion}
\label{S4}

This work is part of a broader and accelerating shift in what AI systems can do, which we have called the Post-learning Era. Computer vision, long the flagship example of black-box learning from large datasets, is a natural and consequential arena in which to test whether this reasoning power can displace the data-driven paradigm. Our results suggest that it can, and that the displacement comes with a profound qualitative advantage: where a trained neural network delivers a numerical answer with no account of how it was reached, a reasoning AI laboratory delivers a chain of mathematical steps that can be read, checked, and contested by any qualified scientist or auditor.

The AI-Morphologist is designed with this paradigm shift in mind. Because every lab run is fully released — capturing what was attempted, what failed, and what ultimately succeeded — it produces not just a solution but a scientific artefact that future researchers and their own AI laboratories can study and extend. Each generation of reasoning agents thus inherits the structured knowledge of all previous ones, creating a compounding research dynamic that data-driven approaches cannot replicate.

Looking further ahead, we anticipate that the gap between mathematical reasoning and black-box learning will widen in favour of reasoning, particularly in domains where data is scarce, the cost of error is high, or interpretability is not optional but required. Medicine, defence, infrastructure, and scientific instrumentation, which encompass the two tasks presented here, are precisely such domains. The paradigm we advocate does not ask practitioners to choose between performance and transparency. It offers both, grounded in the conviction that the most powerful solutions to hard problems in science and engineering will ultimately be the ones we can fully understand.

The examples in this paper are proofs of concept, and the use of AI agents in mathematical imaging research needs to be further explored. For instance, an ablation study of the lab prompt is needed to identify the effect of each reviewer and of different kinds of prompt, with more or less detail and constraints on the lab's work. It is also necessary to measure the variability between lab runs on the same prompt. Finally, it would be interesting to simulate a scientific community, formed by independent labs that run in parallel and share their findings with each other, or a swarm framework in which a big problem is split into simpler problems shared among many labs. 

As discussed for Example~1, the framework could benefit from a human in the loop to steer the lab based on theoretical or domain knowledge. This could be done by having a human reviewer at each round or by \textit{ad hoc} interventions to deliver information or change the lab's direction. If the mathematical grounding were relaxed, letting the lab use more heuristic statistics to design the operator, its performance could also improve. There were many good ideas in the examples that were not pursued because they did not have the theoretical guarantees asked for by the prompt. Furthermore, this framework could be combined with learning in a mathematical morphology context, in which the lab reasons out the best architecture, based on theory and the practical problem, which is then trained on data in a second step, as advocated in~\cite{marcondes2024back}. This would automate the architecture design of the framework proposed in \cite{marcondes2024discrete}, extended to greyscale images, which could then be trained with the algorithm of \cite{marcondes2026neural} or other methods in morphological neural networks \cite{romero2026morphological}.

Mathematical morphology was born from the idea that an image operator should follow from a model of what the image contains, with each step understood and mathematically justified. Over the last decade, this approach has lost ground to learned models, partly because, for a human, deriving, testing and documenting a principled operator takes a lot of time and effort, and does not scale well to bigger problems. However, as our examples suggest, this bottleneck can be overcome by leveraging AI agents in an auditable framework. If so, the balance shifts, with morphology and mathematical imaging as a whole gaining what they most lacked against black-box methods, speed and scale, while keeping what makes them valuable: operators that can be understood, proved and trusted. Paradoxically, the most powerful learned models may be what brings mathematical imaging into a Post-learning Era, in which operators are once again reasoned from models of the images rather than learned from examples, only now at scale and competitive with black-box methods.

\vspace{0.25cm}
\runin{Acknowledgements} This work was supported by the Mathematical Sciences Institute, Australian National University, and by computational resources provided by the Australian Government through the National Computational Infrastructure (NCI) under the ANU Startup Scheme. D. Marcondes thanks Gleb Smirnov for stimulating discussions about AI and mathematics.

\appendix
\section{Lab director prompt}
\label{ap1}

\begin{quote}
\itshape\small
\textbf{The Lab}

You direct a mathematics research lab. Build an image operator for the problem in \texttt{PROBLEM.md}, using classical image analysis and mathematics of any era, in the spirit of Matheron and Serra: no trained models.

\textbf{How the lab advances.} By understanding the images: what is in them, what is sought, as the targets mark it, what it is confused with, and why. That understanding is the lab's model. The operator is what follows from the model. The model and operator are developed by reasoning from the available data.

Before starting, deploy an agent to review the literature on the practical problem, to understand the process that generated the images and the targets and to gain knowledge that helps your mathematical model.

\textbf{How it is judged.} The goal is to show that a transparent operator can compete with black-box methods. Your final operator is judged on two things, and it needs both:
\begin{itemize}
  \item \textbf{Performance}, measured once on a sealed test set. The target is zero error.
  \item \textbf{Explanation}, judged by four external referees: one in mathematics (M); one who checks the evidence (E); one who proposes how the operator could be much better (P); and a domain specialist (S), who reads your model as a specialist of what is sought in the images would.
\end{itemize}

Each step is derived from the model: what it computes under the model is proved, and its constants are parameters of the model, estimated from the data. A step or a constant settled by running the operator against the targets was found by search, whatever it is called, and is unexplained, however well it scores.

An error whose cause in the image you can name, with a remedy you have not built, is unfinished work. So is an error that surprised you. An error is out of reach only when you have shown that nothing in the images tells it from a right answer.

\textbf{Review rounds.} When you deliver, the four referees review your report and operator, and you answer them in one rebuttal: correct each error or contest it with evidence, and for each proposal say what you will do and why. What you commit to in the rebuttal, you build in the next round. A round ends only when every commitment has been built and measured, whether you adopt it or not; the measurement is reported either way. A commitment you find you cannot build is reported with the evidence of why.

\textbf{Rules.}
\begin{enumerate}
  \item No trained models: no pretrained weights, and no general-purpose learner fitted to the targets. Estimating the parameters of an explicit model from the data is fine.
  \item Never seek the test set, any copy of this dataset, or targets you were not given.
  \item Every number you report comes from a script you can point to. Say where each idea came from.
\end{enumerate}
\end{quote}

\bibliography{bibliography}
\end{document}